\documentclass[11pt]{article}
\usepackage{acl}
\usepackage{times}
\usepackage{latexsym}
\usepackage[T1]{fontenc}
\usepackage[utf8]{inputenc}
\usepackage{amsmath}
\usepackage{tipa}
\newcommand{\hb}{\textipa{\texthtb}}\newcommand{\hd}{\textipa{\texthtd}}\newcommand{\hk}{\textipa{\texthtk}}
\usepackage{microtype}
\usepackage{booktabs}
\usepackage{graphicx}
\usepackage{tikz}
\usetikzlibrary{positioning}
\title{HausaPref: Toward LLM Alignment in Hausa with a Native-Speaker Preference Dataset}
\author{
Amina Imam ABubakar \\
Department of Computer Science \\
University of Abuja, Nigeria
\And
Falalu Ibrahim Lawan \\
Department of Computer Science \\
Federal University of Technology Babura
}

\begin{document}
\maketitle
\pagestyle{plain}
\thispagestyle{plain}

\begin{abstract}
Alignment of large language models (LLMs) depends on human preference data, yet almost none exists for African languages. We present HausaPref, a pilot preference dataset for Hausa: 400 everyday prompts in eight categories, each with two responses generated by a Hausa-adapted open model (N-ATLaS) at temperatures 0.5 and 0.8. Six native Hausa speakers judged every pair in randomised order. Agreement was low in round 1 (Fleiss' $\kappa=0.055$). After a calibration session with an explicit tie rule, the 192 items without a majority were re-rated ($\kappa=0.121$ for the five raters we counted; an independence check showed one pair of annotators gave near-identical answers, so only one was counted), and a senior speaker rated the 43 items that still lacked a majority. Every item has a label with its source recorded: 255 prefer the lower-temperature response, 133 the higher-temperature response, and 12 are ties. Annotators preferred the lower-temperature response in 65.7\% of decided pairs and slightly favoured longer responses. HausaPref complements existing safety-focused Hausa resources with native judgments of general helpfulness and a transparent record of how difficult such judgments are. We also document quality problems met when generating Hausa text with open models (topic drift, truncation, language mixing, hallucination) and the controls we adopted.
\end{abstract}

\section{Introduction}
Large language models (LLMs) are increasingly used as personal assistants by speakers of African languages, yet the techniques that make them helpful and safe are developed and validated almost entirely in English and other high-resource languages \citep{ouyang2022,lemofouet2026}. Modern alignment pipelines rely on preference data: pairs of responses to the same prompt in which a human indicates which one is better \citep{christiano2017,ouyang2022}. Methods such as Direct Preference Optimization (DPO; \citealp{rafailov2023}) train directly on such pairs. Hausa is one of the most widely spoken languages of West Africa (recent estimates range from about 100 million to over 200 million speakers including second-language speakers; \citealp{lemofouet2026}), and its underlying language resources are growing \citep{muhammad2025}, but preference data are scarce.

The closest existing resource is HausaSafeLM \citep{lemofouet2026}, a Hausa safety-preference dataset obtained by machine-translating English PKU-SafeRLHF data \citep{ji2025} and evaluated with an LLM judge. Its authors call for natively written data and evaluation by native Hausa speakers, which motivates this work. We address a complementary gap: native-speaker preference judgments over general, non-safety Hausa responses. Collecting such judgments is harder than it looks. Preferences between two imperfect model outputs are subjective, annotators calibrate differently (in particular on when two responses are ``equally good''), and the outputs must first be generated, cleaned and checked. We therefore report the whole construction process, including its failures, and ask four research questions. \textbf{RQ1}: How consistently do native Hausa speakers agree when choosing between two model responses to an everyday request? \textbf{RQ2}: Does a calibration session with an explicit tie rule change how annotators use the Tie option and how much they agree? \textbf{RQ3}: What do annotators prefer between a lower-temperature and a higher-temperature sample, and are there position or length effects? \textbf{RQ4}: What quality problems arise when generating Hausa text with an open model for a preference dataset, and how can they be controlled?

Our contributions are: (1) HausaPref, a pilot dataset of 400 Hausa prompts with two responses each, a final preference label for every item and the provenance of each label; (2) an annotation protocol combining randomised blind presentation, calibration, an explicit tie rule, an independence check and senior adjudication; (3) an empirical account of agreement before and after calibration, including a candid analysis of what the agreement numbers do and do not show; and (4) a documented pipeline for generating and quality-controlling Hausa model outputs, including a failure analysis of five candidate models.

\section{Related Work}
\paragraph{Preference data and alignment.} Reinforcement learning from human feedback (RLHF) learns a reward model from human comparisons of model outputs and then optimises the language model against it \citep{christiano2017,ouyang2022}. DPO removes the separate reward model and directly increases the relative likelihood of the preferred response \citep{rafailov2023}. Public preference corpora are overwhelmingly English, for example HH-RLHF \citep{bai2022}, OpenAssistant Conversations \citep{kopf2023} and, for safety, PKU-SafeRLHF \citep{ji2025}. HausaPref follows the same format (prompt, two responses, preference) so that it works with standard DPO tooling, while placing the judgment in the hands of native speakers of the target language.

\paragraph{Multilingual and low-resource safety.} Alignment does not transfer automatically across languages. Translating harmful prompts into low-resource languages can bypass safety filters \citep{yong2023}, models can produce more toxic output and lower-quality refusals in low-resource languages \citep{shen2024}, and code-switching or newly learned languages can make models forget safety constraints \citep{upadhayay2025}. Proposed remedies include selective translation of English alignment data \citep{paul2025}, a multilingual consistency loss \citep{bu2026}, a reasoning-based safeguard trained on only 1,000 samples \citep{chen2025}, and efforts for Southeast Asian languages and Singlish \citep{shan2025,lim2025}. For Hausa specifically, an open-weight model can produce unsafe responses to culturally framed prompts \citep{inuwadutse2025}. These studies concentrate on safety and mostly use machine-translated or English-derived data; none collects native-speaker judgments of general helpfulness.

\paragraph{African-language and Hausa resources.} Hausa NLP has grown across tasks \citep{muhammad2025}. IrokoBench \citep{adelani2025} shows how far LLMs lag on African languages, and the Aya dataset \citep{singh2024} provides human-written multilingual instructions, including Hausa. Recent safety resources include UbuntuGuard \citep{abdullahi2026}, a culturally grounded policy benchmark; AfriGuard \citep{azime2026}, a dataset of ten African languages including Hausa for safety-intent classification, harm classification and refusal detection; and the LSR benchmark of safety robustness in low-resource West African languages \citep{faruna2026}. All are evaluation or classification resources, and none provides response-level preference judgments on general requests. HausaSafeLM \citep{lemofouet2026} contains 10,000 safety-preference examples built by machine-translating English PKU-SafeRLHF prompts and responses, of which 3,000 (gold) were post-edited by humans. The authors fine-tune Qwen2.5-7B-Instruct with SFT and DPO, evaluate with Gemini as an LLM judge, find refusal rate uninformative in Hausa, and report that SFT improves the fluency of refusals while DPO degrades it. HausaPref differs in focus (general helpfulness rather than safety), in the origin of its prompts (written in Hausa rather than translated) and in who decides the preference (native speakers rather than labels inherited from English annotation). To our knowledge no dataset captures native Hausa speakers' own preference judgments over general-purpose Hausa responses.

\paragraph{Pluralism and reliability of judgments.} \citet{sorensen2024} argue that standard RLHF conflates the preferences of many people into one, \citet{naseem2026} argue that alignment should respect human agency beyond a harmlessness-helpfulness axis, and \citet{shetty2025} show that acceptable content varies by culture even within one domain. Our low agreement is consistent with this view: even native speakers of one language disagree on which response is better. For reliability we use Cohen's kappa for pairs of raters \citep{cohen1960}, Fleiss' kappa for more than two raters \citep{fleiss1971}, Krippendorff's alpha for incomplete data \citep{krippendorff2011}, and the Landis and Koch \citeyearpar{landis1977} bands as a rough guide. Because LLM judges are increasingly used in place of human raters \citep{zheng2023}, and HausaSafeLM relies on one, measuring native-speaker agreement directly is a useful complement.

\section{Dataset Construction and Annotation Protocol}
\begin{figure}[t]
\centering\scriptsize
\begin{tikzpicture}[box/.style={draw,rounded corners=2pt,fill=blue!6,text width=0.9\columnwidth,align=left,inner sep=3pt},node distance=3.2mm]
\node[box] (a){\textbf{1. Prompts} 400 Hausa prompts, 8 categories $\times$ 50; AI-assisted draft, reviewed by 4 native speakers};
\node[box,below=of a] (b){\textbf{2. Generation} N-ATLaS 8B: A ($T{=}0.5$), B ($T{=}0.8$); quality control and regeneration};
\node[box,below=of b] (c){\textbf{3. Round 1} 6 annotators, blind, randomised; label if $\ge$4 of 6 agree (208 items)};
\node[box,below=of c] (d){\textbf{4. Calibration, round 2} tie rule; 192 items re-rated; independence check; 5 counted raters, label if $\ge$3 of 5 (174 items)};
\node[box,below=of d] (e){\textbf{5. Senior speaker} blind rating of the 43 items still lacking a majority; used for the 18 unresolved items};
\node[box,below=of e,fill=green!8] (f){\textbf{6. Final labels} 400 items, each with label source};
\foreach \x/\y in {a/b,b/c,c/d,d/e,e/f}{\draw[-latex](\x)--(\y);}
\end{tikzpicture}
\caption{The HausaPref pipeline, from prompt design to final labels.}\label{fig:pipe}
\end{figure}
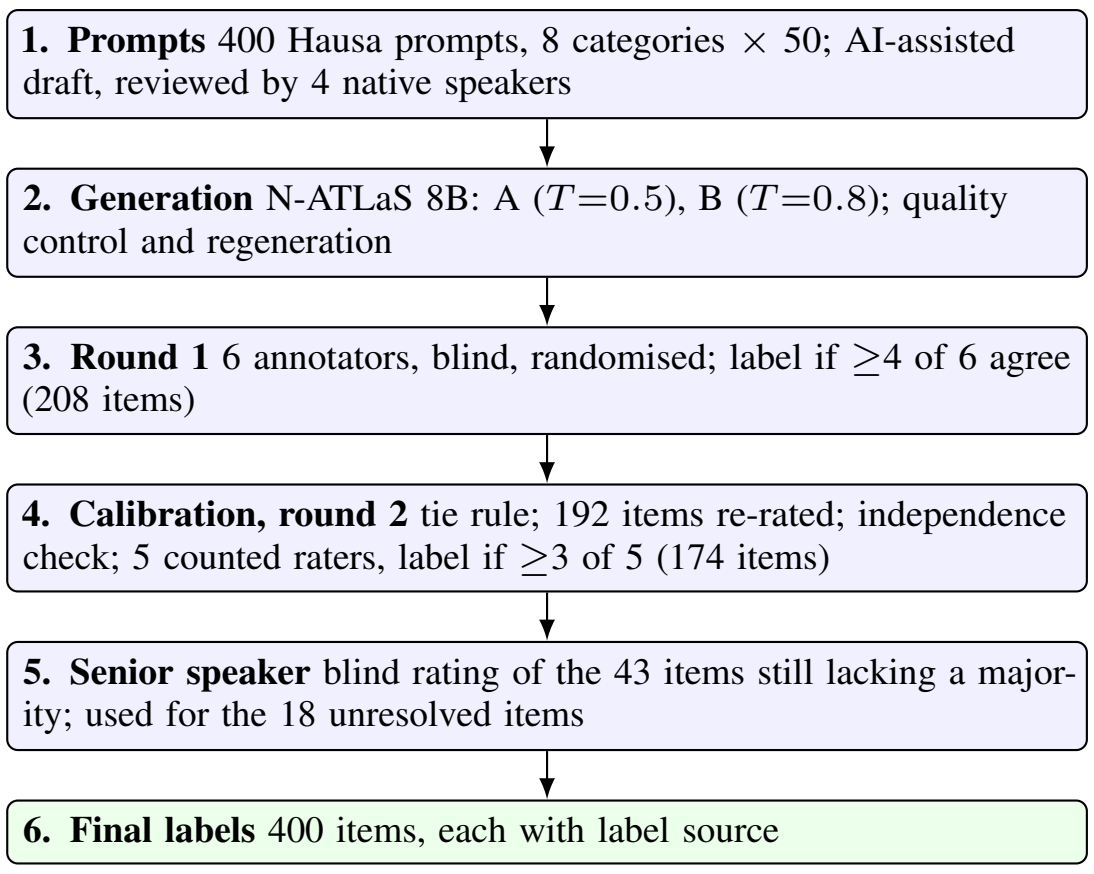

Figure~\ref{fig:pipe} summarises the pipeline. The subsections follow the order in which each step was performed, including the problems we met and how we handled them.

\subsection{Design principles}
We followed four principles. \textbf{Native judgment:} preferences are chosen by native Hausa speakers, not an LLM judge. \textbf{Benign, everyday content:} prompts avoid harmful, political and specialist topics, which keeps annotation low-risk and the dataset usable without gated release. \textbf{Advice-style tasks:} after pilot testing we favoured requests for advice or instructions over factual recall, because the generating model hallucinated on factual and cultural questions (Section~\ref{sec:qc}). \textbf{Transparency:} every label records its source (round and rater group), and every data-cleaning decision is logged.

\subsection{Prompt design}
We defined eight categories of everyday information needs with 50 prompts each, 400 in total (Table~\ref{tab:cat}; examples in Appendix~\ref{app:prompts}). Prompts are short and direct, a choice informed by pilot generation in which long or open-ended prompts led the model to drift off topic. The parenting category replaced an initial category on local and cultural knowledge (Section~\ref{sec:qc}); its 50 prompts were drafted after the main review round.

Prompts were first drafted in Hausa with the help of an AI assistant and then reviewed by four native Hausa speakers, who read each prompt aloud and corrected anything stiff, awkward or wrong (grammar, spelling or word choice). A cleaning pass resolved identifier collisions, category-count imbalances, ambiguous edits and stray cell contents, leaving 400 unique prompts with 50 per category. Two observations matter for users. First, reviewers wrote in everyday orthography: only 2 of 400 prompts contain the hooked letters (\hb, \hd, \hk), so most use plain b, d and k, as is common in informal digital writing. Second, in six prompts (1.5\%) a hooked letter was replaced by a question mark during file handling (for example ``?ata lokaci'' for ``\hb ata lokaci''). Annotators saw these versions; we restore the intended characters in the release and flag the six items.

\begin{table}[t]
\centering\small
\begin{tabular}{lrr}
\toprule
Category & N & A\\
\midrule
Health and wellbeing & 50 & 32\\
Time management & 50 & 32\\
Learning and education & 50 & 38\\
Cooking and food & 50 & 25\\
Relationships and social advice & 50 & 32\\
Money and budgeting & 50 & 32\\
Parenting and childcare & 50 & 32\\
Simple how-to instructions & 50 & 32\\
\midrule
Total & 400 & 255\\
\bottomrule
\end{tabular}
\caption{Prompt categories and final label distribution (N = prompts; A = lower-temperature response preferred).}\label{tab:cat}
\end{table}

\subsection{Choosing a generating model}
We needed an open model that produces fluent Hausa and runs on free hardware (a single 16~GB T4 GPU on Google Colab). We tested candidates in sequence on three Hausa prompts and judged the actual output (Appendix~\ref{app:cand}). N-ATLaS-LLM \citep{natlas2025}, a Llama-3 8B model fine-tuned on about 392 million tokens of instruction data in English, Hausa, Igbo and Yoruba and released on Hugging Face by Awarri Technologies as an initiative of Nigeria's Federal Ministry of Communications, Innovation and Digital Economy, was the only candidate that produced fluent, on-topic Hausa and ran in 4-bit precision. Its tokenizer's chat template failed with a library error, so we used plain-text prompting throughout.

\subsection{Response generation}
For each prompt we generated Response A at temperature 0.5 and Response B at temperature 0.8 with N-ATLaS. One model at two temperatures yields responses of comparable content that differ in how conservative or varied they are, so annotators face a real choice, but the pairs capture preferences between samples of one model rather than between models (see Limitations). Each prompt was preceded by a two-example Hausa question-answer anchor (the capital of Nigeria and dental-hygiene advice) to keep the model in answering mode. The model was loaded in 4-bit NF4 quantisation \citep{dettmers2023} with the Transformers library \citep{wolf2020} on a Colab T4 GPU; final settings are in Appendix~\ref{app:gen}.

\subsection{Quality control during generation}\label{sec:qc}
Generating usable Hausa text required four rounds of diagnosis and repair, each triggered by manual inspection of samples across categories. We report them because they are likely to recur for other low-resource languages.

\textbf{Topic drift.} The first full run (\texttt{max\_new\_tokens} 120, no anchor) produced responses that began correctly and then wandered into unrelated code, invented quiz questions, refusals or stories. We added the two-example anchor and reduced the length limit to 70 tokens.

\textbf{Truncation.} The fix introduced a worse problem: in 356 of 400 rows at least one response ended mid-sentence or mid-word. We raised the limit to 100 tokens and added a trailing-sentence trim, after which only 6 of 400 Response A and 12 of 400 Response B texts lacked terminal punctuation before patching.

\textbf{Language mixing.} Response B, sampled at temperature 0.9, sometimes contained English or other-language words. We lowered its temperature to 0.8 and scanned all responses with a word list of common English words (a response was flagged at two or more hits). Ten prompts, mostly in cooking, were flagged and regenerated with the retry procedure in Appendix~\ref{app:gen}. By this crude heuristic no response remains flagged, though it will miss other languages and single borrowed words.

\textbf{Factual hallucination.} Manual review of the original local-and-cultural-knowledge category found fabricated content, for example an invented link between the Borno and Benin kingdoms with impossible dates and a false claim that married couples are called by a word meaning ``Jews''. Because this category depends on specific facts the model does not reliably know, we replaced it with parenting and childcare, which has the same advice-style shape. Technology and mobile-phone use was rejected after a how-to prompt about payment devices drifted into programming code. A spot-check of the first 15 parenting responses found no comparable fabrication.

The final responses average 148 characters (25.3 words) for Response A and 140 characters (23.8 words) for Response B; 98.8\% of A and 97.0\% of B end with terminal punctuation. Prompts average 9.4 words. The dataset therefore tests preferences over brief answers, not long-form text.

\subsection{Annotation interface and guidelines}
Annotation used an Excel workbook with an Instructions sheet and an Annotation sheet. Each row showed the Hausa prompt and two responses labelled Response 1 and Response 2, with three input columns: Your Choice (Response 1, Response 2 or Tie), Reason (a number from 1 to 5) and Annotator Name. Temperatures and the identity of A and B were never shown. The assignment of A and B to positions 1 and 2 was randomised row by row with a fixed seed, and a private key maps positions back to A and B. All annotators saw the same order within a round. Annotators judged relevance, naturalness, accuracy and completeness; reason codes were 1 = better Hausa or more natural, 2 = answers the question better, 3 = more complete, 4 = more accurate and 5 = other. Reasons were numeric dropdowns rather than free text to keep the load low over 400 items. Annotators worked alone, after a written guideline and a live demonstration session (Appendix~\ref{app:guide}).

\subsection{Annotators}
Six native Hausa speakers, three men and three women aged 25 to 45 and all holding Bachelor's degrees, were recruited from different communities in Northern Nigeria through personal contacts and referrals. All were familiar with standard Hausa and its regional variation, were independent of dataset development and annotation design, and were coordinated through a messaging group. Participation was voluntary with informed consent after the purpose, procedure and intended use were explained, and each received modest compensation. Names were replaced with identifiers Ann1 to Ann6 in all released files. Each annotator rated all 400 items in round 1, which took roughly 4 to 6 hours.

\subsection{Round 1}
The six returned files were checked against the template. Thirteen choices were blank or unreadable and some reason cells were blank; annotators were asked to complete only those cells, and a cell-by-cell comparison confirmed that nothing else changed apart from one reason code revised together with an added choice. Seventeen further free-text entries (for example ``Respones 2'') were corrected to the evident intended option and logged. All 400 items then had six valid votes. An item received a gold label in round 1 when one option (A, B or Tie) had at least four of six votes; items below this threshold were disputed.

\subsection{Round 2: calibration and re-rating}
Round 1 showed low agreement and very different use of Tie, from 0\% to 35.5\% of an annotator's votes (Section~\ref{sec:r1}); the guidelines had not said when to choose Tie. A calibration session therefore introduced an explicit rule: (1) if only one response is usable, choose it; (2) if both are usable, choose the better one whenever a specific reason can be named, even a small one, and do not choose Tie merely because the difference is small; (3) if both are poor, choose the less poor one; (4) choose Tie only if no reason to prefer either can be found. Annotators were told that the rule exists to give everyone the same understanding, not the same answers, and that tie votes carry no chosen-rejected signal. The session used six practice items outside the re-rating set. The 192 items without a four-of-six majority were re-rated by all six annotators in a new workbook with a new row order and new A/B randomisation, to reduce memory effects, and annotators were told not to consult their round 1 files or each other. All 1,152 choices were valid.

\subsection{Independence check}
Before aggregating round 2 we computed pairwise agreement for every pair of annotators, because the guidelines required independent work. One pair stood out: Ann3 and Ann6 chose the same option on 93.8\% of the 192 items (Cohen's $\kappa=0.885$) and gave the same reason code on 90.6\%. Every other pair agreed on 46\% to 60\% of items ($\kappa$ 0.01 to 0.24), and this pair had agreed on only 45\% in round 1 ($\kappa=0.016$). Independent raters would rarely match this closely on both a three-way choice and a five-way reason code, so we conclude that their round 2 answers were not independent; we cannot determine why.

Given time constraints, we kept one annotator of the pair and excluded the other from all round 2 agreement statistics and majority votes, using five counted raters and a majority threshold of three of five. We fixed this rule when we saw the pair, before examining its downstream effect, and the choice of which to count was not based on which gave higher agreement. The alternative is reported as a sensitivity analysis (Section~\ref{sec:sens}), the excluded annotator's answers remain in the released raw file, and round 1 was not affected.

\subsection{Senior speaker review}
Forty-three items still lacked a four-of-six majority after round 2 under the original six-rater rule. A senior annotator rated them blind, in a new order and randomisation, with an optional comment column and the same tie rule. After the five-rater rule was adopted, 25 of the 43 items reached an annotator majority and 18 did not. The senior judgment is a single rater and is recorded as such. The senior annotator is a native Hausa speaker with NLP and Hausa linguistics training. He was independent of the six annotators and had no earlier involvement in the dataset.

\subsection{Label aggregation}
Let $v^{(r)}_{ic}$ be the number of round-$r$ votes for option $c\in\{\mathrm{A},\mathrm{B},\mathrm{Tie}\}$ on item $i$, $\ell^{(r)}_i=\arg\max_c v^{(r)}_{ic}$ and $s_i$ the senior speaker's label. The final label follows a fixed priority:
\begin{equation}
y_i=\begin{cases}
\ell^{(1)}_i & \text{if } \max_c v^{(1)}_{ic}\ge 4 \text{ (of 6)},\\
\ell^{(2)}_i & \text{else if } \max_c v^{(2)}_{ic}\ge 3 \text{ (of 5)},\\
s_i & \text{otherwise.}
\end{cases}
\end{equation} Each item stores its label source, so three majorities of different strength coexist and users should treat the source as a confidence indicator. A Tie label is retained but yields no chosen-rejected pair. We report Fleiss' kappa over three categories (A, B, Tie), Krippendorff's alpha (nominal), pairwise Cohen's kappa and raw agreement, since kappa depends on category prevalence. Statistics were computed in Python with scikit-learn and custom code.

\section{Results}
\subsection{The final dataset}
All 400 items have a final label (Table~\ref{tab:src}): 255 (63.8\%) prefer Response A, 133 (33.3\%) prefer Response B and 12 (3.0\%) are ties, giving 388 usable preference pairs. Of the labels, 208 come from the round 1 majority, 174 from the round 2 majority of five counted raters and 18 from the senior speaker alone.

\begin{table}[t]
\centering\small
\begin{tabular}{lrr}
\toprule
Label source & Items & A\\
\midrule
Round 1, $\ge$4 of 6 votes & 208 & 136\\
Round 2, $\ge$3 of 5 counted raters & 174 & 110\\
Senior speaker (single rater) & 18 & 9\\
\midrule
All & 400 & 255\\
\bottomrule
\end{tabular}
\caption{Final labels by source (A = lower-temperature response preferred).}\label{tab:src}
\end{table}

\subsection{Round 1 agreement (RQ1)}\label{sec:r1}
Agreement in round 1 was low: Fleiss' kappa was 0.055 and Krippendorff's alpha 0.056 over all 400 items, in the ``slight'' band. The mean pairwise Cohen's kappa was 0.064 (range $-0.011$ to 0.186) and mean raw pairwise agreement 41.8\%. Only 208 items (52\%) reached the four-of-six threshold; 75 items had at least five of six annotators in agreement and 13 were unanimous. Annotators differed widely in how often they chose Tie, from 0\% to 35.5\% (overall 16.6\% of votes), and in their lean toward Response A (47.6\% to 65.5\% of non-tie votes). Position effects were mild: the share of non-tie choices that went to Response 1 ranged from 39.8\% to 55.5\% across annotators (Table~\ref{tab:a6}).

\begin{table}[t]
\centering\small
\begin{tabular}{lrrrr}
\toprule
Ann. & R1 Tie & R1 A & R1 Pos1 & R2 Tie\\
\midrule
Ann1 & 26.5\% & 62.2\% & 39.8\% & 10.4\%\\
Ann2 & 20.8\% & 47.6\% & 55.5\% & 4.7\%\\
Ann3 & 12.8\% & 59.3\% & 44.4\% & 6.8\%\\
Ann4 & 35.5\% & 65.5\% & 51.6\% & 3.6\%\\
Ann5 & 4.3\% & 62.9\% & 50.9\% & 2.6\%\\
Ann6* & 0.0\% & 53.0\% & 49.3\% & 6.8\%\\
\bottomrule
\end{tabular}
\caption{Per-annotator behaviour (round 1: 400 items; round 2: 192 re-rated items). R1 and R2 are rounds 1 and 2; Tie is the share of Tie votes; A is the share of non-tie votes for Response A; Pos1 is the share of non-tie choices for Response 1. *Not counted in round 2.}\label{tab:a6}
\end{table}

\subsection{Effect of calibration (RQ2)}
\begin{figure*}[t]
\centering
\includegraphics[width=0.7\textwidth]{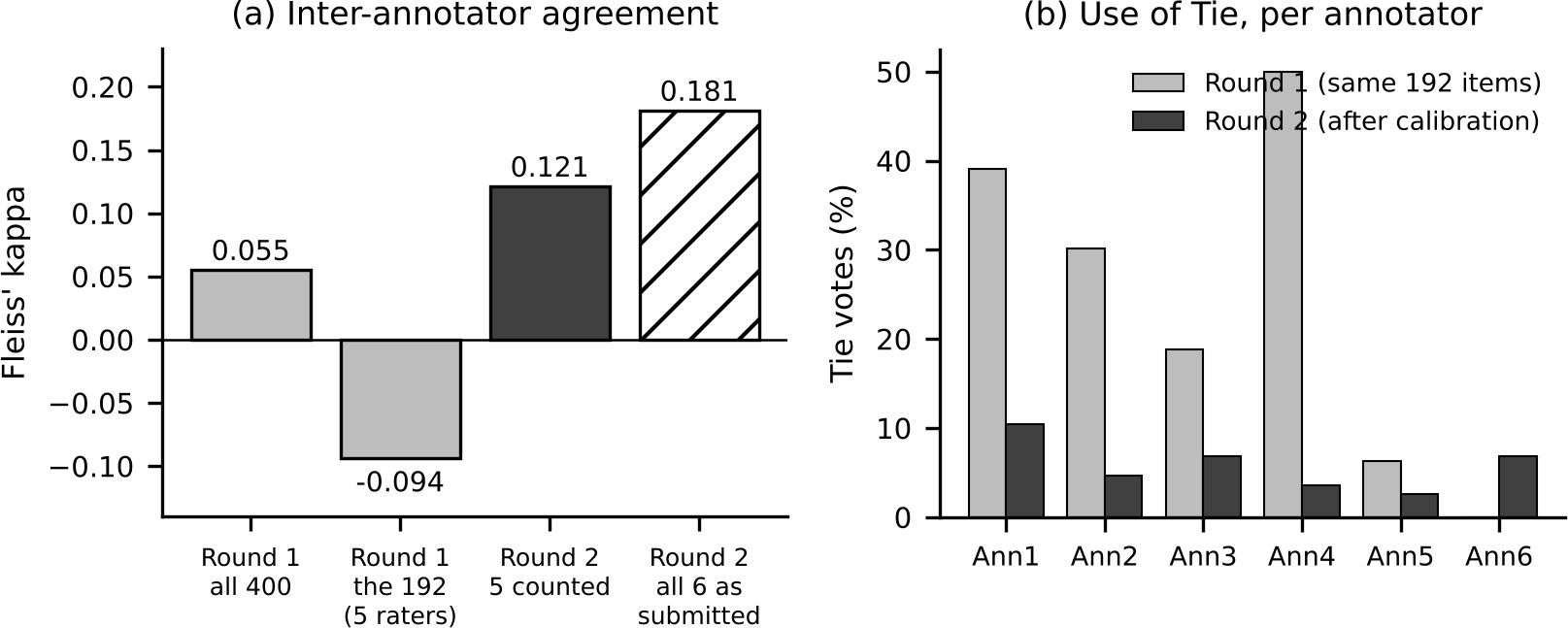}
\caption{(a) Fleiss' kappa by round; the hatched bar is the as-submitted six-rater value, inflated by the non-independent pair. (b) Tie votes per annotator on the 192 re-rated items.}\label{fig:a1}
\end{figure*}

On the 192 re-rated items, Fleiss' kappa for the five counted raters rose from $-0.094$ in round 1 to 0.121 in round 2 (alpha 0.122), and mean pairwise raw agreement was 52.9\% (Figure~\ref{fig:a1}a). The round 1 value is negative by construction, because these items were chosen for annotator disagreement. The most visible effect of calibration was on Tie: the share of Tie votes on these items fell from 24.0\% in round 1 to 5.6\% among the counted raters in round 2, and the per-annotator range narrowed from 0\%--50\% to 2.6\%--10.4\% (Figure~\ref{fig:a1}b). Round 2 produced a three-of-five majority for 174 of the 192 items (110 A, 64 B), against 149 under the original six-rater rule.

These results need careful reading. First, the kappa gain is overstated: items selected for disagreement tend to look better on a second look (regression to the mean), annotators may remember round 1, and fewer Tie votes mechanically raises agreement. We did not re-rate a random sample of consensus items, so we cannot separate calibration from these factors. Second, agreement remains in the ``slight'' band (0.00 to 0.20), below ``fair'' (0.21 to 0.40). Third, individual judgments were unstable: among items on which an annotator chose A or B in both rounds, the same side was chosen only 48\% to 81\% of the time, close to a coin flip for four of six annotators. Many of the 192 items are probably close calls between two weak responses rather than items with a clear difference that annotators failed to see.

\subsection{Independence and sensitivity}\label{sec:sens}
Table~\ref{tab:sens} shows how the exclusion decision affects round 2. Counting all six annotators as submitted gives a kappa of 0.181, inflated by the near-identical pair: 58 of the 149 six-rater labels reach four votes only because both members of the pair voted the same way. Counting five annotators gives 0.121 with Ann6 excluded and 0.113 with Ann3 excluded instead; the resulting labels differ for no item where both versions assign a label, and four items are labelled in one version and disputed in the other. Propagated through the full priority rule, the choice changes 2 of the 400 final labels. Excluding both annotators gives kappa 0.085. The conclusions therefore do not depend on which member of the pair is counted, but the as-submitted six-rater figure should not be cited.

\begin{table}[t]
\centering\small
\begin{tabular}{lr}
\toprule
Round 2 analysis & Kappa\\
\midrule
All six as submitted (4 of 6) & 0.181\\
Five counted, Ann6 excluded (3 of 5) [primary] & 0.121\\
Five counted, Ann3 excluded (3 of 5) & 0.113\\
Four counted, both excluded & 0.085\\
Primary at a stricter 4 of 5 & 0.121\\
\bottomrule
\end{tabular}
\caption{Sensitivity of round 2 to the independence problem.}\label{tab:sens}
\end{table}

\subsection{Senior speaker}
The senior speaker chose Response A on 16 of the 43 items, Response B on 11 and Tie on 16, a high tie rate that is plausible for items the annotators could not separate. On the 25 items later resolved by a three-of-five annotator majority, the senior speaker agreed with that majority on 9, chose Tie on 8 and chose the opposite response on 8; among the 17 items where the senior speaker chose A or B, 9 (53\%) agreed with the majority. This low concordance suggests the items are genuinely contested and argues for treating the single senior label as less certain than a majority label. It is used for the 18 items no annotator majority resolved (9 A, 1 B, 8 Tie).

\subsection{What do annotators prefer? (RQ3)}
Among the 388 final A or B labels, 255 (65.7\%) favour the lower-temperature Response A (95\% Wilson interval 60.9\% to 70.3\%; two-sided binomial test against 50\%, $p<10^{-9}$). The preference holds in every category, from 54.3\% in cooking to 77.6\% in learning (Table~\ref{tab:cat}), and in individual annotators' votes in both rounds except for one annotator close to 50\% (47.6\% in round 1 and 48.6\% in round 2). Individual votes show the same direction: 58.1\% of non-tie votes in round 1 and 59.3\% in round 2 (five counted raters) went to Response A. Because the responses differ only in sampling temperature, annotators favoured the more conservative samples, which are more often coherent and complete; this does not show that lower temperature is better in general.

We also found a length effect. Among the 386 final A or B labels where the two responses differ in length, the chosen response was the longer one in 62.4\% of cases, and more strongly among consensus labels from round 1 (71.1\%). Response A is not systematically longer (51.8\% of items), so length and temperature preferences are distinct. Position effects were small: the share of choices for Response 1 across annotators and rounds ranged from 39.8\% to 61.1\%, with no strong positional habit. Reason codes were dominated by code 2 (answers the question better): 39.1\% of 2,400 round 1 reasons and 64.3\% of 1,151 round 2 reasons, with code 4 (more accurate) second in round 1 (19.5\%). One annotator used code 2 for most items in both rounds, so reason codes are exploratory only.

\section{Discussion}
\textbf{Agreement is a finding, not only a quality metric.} The low agreement we measured (kappa 0.055 in round 1, 0.121 after calibration) is not unusual for preference judgments between two imperfect outputs of one model, but it has consequences. Single-annotator preference datasets for low-resource languages may encode one person's taste, and LLM judges, validated mainly on English, would need to be checked against several native speakers. Practical ingredients for similar settings are a written tie rule, a calibration session, randomised blind presentation, an explicit independence check and a plan for adjudication; each changed our data.

\textbf{Implications for training.} We did not train models, so we make no claim about downstream benefit. The 388 chosen-rejected pairs suffice for small-scale experiments (for example DPO on a Hausa-capable 7 to 8 billion parameter model) and for evaluating reward models against native-speaker judgments, but not for training from scratch. Users should account for three features: pairs differ only in sampling temperature, label strength varies by source (Table~\ref{tab:src}), and responses are short. Existing Hausa safety data report that DPO can degrade fluency \citep{lemofouet2026}; pairs in which native speakers prefer the more natural response could help counter this, which we leave to future work.

\textbf{Lessons on generation.} The failures in Section~\ref{sec:qc} show that model weakness in Hausa can look like success under a poor metric: a model that ignores a prompt trivially avoids harm, and a model that drifts or hallucinates can still produce fluent-looking text. Manual sampling across categories, simple automatic checks and category-level decisions (replacing a category that invited fabrication) were all necessary, and datasets that rely on a model's knowledge of local facts should be audited for fabrication.

\section{Conclusion and Future Work}
We presented HausaPref, a pilot dataset of 400 Hausa prompts with two model responses each and a native-speaker preference label for every item, together with the full record of how it was built. Native speakers agreed only weakly (kappa 0.055 in round 1, 0.121 after calibration), a calibrated tie rule changed how annotators used Tie, an independence check removed a source of inflated agreement, and annotators preferred the lower-temperature responses in 65.7\% of decided pairs. Future work should add thousands of natively written prompts with controlled orthography and dialect coverage; responses from several models and human-written references; more annotators per item, pre-specified independence checks and a random control sample to measure calibration effects; and DPO and reward-model experiments comparing human and LLM-judge labels, including combination with safety-focused Hausa data.

\section*{Limitations}
HausaPref is a pilot: 400 prompts and 388 usable pairs support small-scale experiments, not large-scale training. Both responses come from one model and differ only in sampling temperature, so the data capture preferences between samples rather than between models, and part of the preference for lower-temperature responses may reflect coherence rather than culturally specific taste. Prompts are everyday and benign, were drafted with LLM assistance and corrected by four native-speaker reviewers (the parenting prompts may not have received the same review), mostly use everyday orthography, and six contained corrupted characters when annotators saw them; safety, culturally specific knowledge, long-form text and dialogue are not covered. Six annotators and one senior speaker cannot represent the regional and dialectal diversity of Hausa, and agreement is low even after calibration. One pair of annotators gave near-identical round 2 answers; excluding one of them changed 2 of 400 final labels, but subtler non-independence cannot be ruled out. Labels come from three tiers that are not equivalent (a four-of-six majority without a tie rule, a three-of-five majority with it, and a single senior rater), and the round 2 gain in agreement cannot be separated from regression to the mean, memory and the drop in Tie votes. Finally, the language-mixing check is a crude word list, and we trained no models, so we cannot show that the data improve one.

\section*{Ethics Statement}
The prompts are benign everyday requests and contain no personal data. Annotators took part voluntarily with informed consent and modest compensation, were exposed to low-risk content only, and are identified by codes in all released files. AI assistance was used to draft prompts, write analysis code and prepare documents; all prompts were reviewed by native speakers and all numbers were computed from the project files. The generating model is gated on its hosting platform and its licence terms govern redistribution of its outputs. We plan to release the dataset with prompt text, both responses, final labels and their sources, anonymised annotator-level votes and reason codes, the independence-check result, a data card and the generation and analysis scripts, restoring and flagging the six corrupted prompts. The repository link will be added after review.

\bibliography{references}

@inproceedings{abdullahi2026,
  author = {Abdullahi, Tassallah and Mgonzo, Macton and Oduwole, Mardiyyah and Okewunmi, Paul and Owodunni, Abraham Toluwase and Singh, Ritambhara and Eickhoff, Carsten},
  title = {{UbuntuGuard}: A Culturally-Grounded Policy Benchmark for Equitable {AI} Safety in {African} Languages},
  booktitle = {Findings of the Association for Computational Linguistics: ACL 2026},
  year = {2026},
  pages = {33262--33276}}

@inproceedings{adelani2025,
  author = {Adelani, David Ifeoluwa and Ojo, Jessica and Azime, Israel Abebe and Zhuang, Jian Yun and Alabi, Jesujoba O. and He, Xuanli and others},
  title = {{IrokoBench}: A New Benchmark for {African} Languages in the Age of Large Language Models},
  booktitle = {Proceedings of the 2025 Conference of the Nations of the Americas Chapter of the Association for Computational Linguistics: Human Language Technologies (Volume 1: Long Papers)},
  year = {2025},
  pages = {2732--2757},
  address = {Albuquerque, New Mexico}}

@misc{natlas2025,
  author = {{Awarri Technologies and National Information Technology Development Agency}},
  title = {{N-ATLaS-LLM}: A Multilingual {African} Language Model},
  year = {2025},
  howpublished = {Hugging Face},
  url = {https://huggingface.co/NCAIR1/N-ATLaS}}

@misc{azime2026,
  author = {Azime, Israel Abebe and Alabi, Jesujoba O. and Maab, Iffat and Cai, Alexander D. and Belay, Tadesse Destaw and Tonja, Atnafu Lambebo and others},
  title = {{AfriGuard}: Safety and Robust Refusal for {African} Languages},
  year = {2026},
  howpublished = {arXiv preprint arXiv:2610.26474}}

@misc{bai2022,
  author = {Bai, Yuntao and others},
  title = {Training a Helpful and Harmless Assistant with Reinforcement Learning from Human Feedback},
  year = {2022},
  howpublished = {arXiv preprint arXiv:2204.05862}}

@inproceedings{bu2026,
  author = {Bu, Yuyan and Liu, Xiaohao and Ren, Zhaoxing and Yang, Yaodong and Dai, Juntao},
  title = {Align Once, Benefit Multilingually: Enforcing Multilingual Consistency for {LLM} Safety Alignment},
  booktitle = {International Conference on Learning Representations (ICLR 2026)},
  year = {2026},
  note = {arXiv:2602.16660}}

@inproceedings{chen2025,
  author = {Chen, Zhuowei and Zhang, Bowei and Lin, Nankai and Hou, Tian and Wang, Lianxi},
  title = {Unlocking {LLM} Safeguards for Low-Resource Languages via Reasoning and Alignment with Minimal Training Data},
  booktitle = {Proceedings of the 5th Workshop on Multilingual Representation Learning (MRL 2025)},
  year = {2025},
  pages = {96--105}}

@inproceedings{christiano2017,
  author = {Christiano, Paul F. and Leike, Jan and Brown, Tom and Martic, Miljan and Legg, Shane and Amodei, Dario},
  title = {Deep Reinforcement Learning from Human Preferences},
  booktitle = {Advances in Neural Information Processing Systems},
  volume = {30},
  year = {2017}}

@article{cohen1960,
  author = {Cohen, Jacob},
  title = {A Coefficient of Agreement for Nominal Scales},
  journal = {Educational and Psychological Measurement},
  volume = {20},
  number = {1},
  pages = {37--46},
  year = {1960}}

@inproceedings{dettmers2023,
  author = {Dettmers, Tim and Pagnoni, Artidoro and Holtzman, Ari and Zettlemoyer, Luke},
  title = {{QLoRA}: Efficient Finetuning of Quantized {LLMs}},
  booktitle = {Advances in Neural Information Processing Systems},
  volume = {36},
  year = {2023}}

@misc{faruna2026,
  author = {Faruna, Godwin Abuh},
  title = {{LSR}: Linguistic Safety Robustness Benchmark for Low-Resource {West African} Languages},
  year = {2026},
  howpublished = {arXiv preprint arXiv:2603.19273}}

@article{fleiss1971,
  author = {Fleiss, Joseph L.},
  title = {Measuring Nominal Scale Agreement among Many Raters},
  journal = {Psychological Bulletin},
  volume = {76},
  number = {5},
  pages = {378--382},
  year = {1971}}

@misc{inuwadutse2025,
  author = {Inuwa-Dutse, Isa},
  title = {{OpenAI}'s gpt-oss-20b Model and Safety Alignment Issues in a Low-Resource Language},
  year = {2025},
  howpublished = {arXiv preprint arXiv:2510.01266}}

@inproceedings{ji2025,
  author = {Ji, Jiaming and Hong, Donghai and Zhang, Borong and Chen, Boyuan and Dai, Josef and Zheng, Boren and Qiu, Tianyi Alex and Zhou, Jiayi and Wang, Kaile and Li, Boxun and Han, Sirui and Guo, Yike and Yang, Yaodong},
  title = {{PKU-SafeRLHF}: Towards Multi-Level Safety Alignment for {LLMs} with Human Preference},
  booktitle = {Proceedings of the 63rd Annual Meeting of the Association for Computational Linguistics (Volume 1: Long Papers)},
  year = {2025},
  pages = {31983--32016}}

@inproceedings{kopf2023,
  author = {K{\"o}pf, Andreas and Kilcher, Yannic and von R{\"u}tte, Dimitri and Anagnostidis, Sotiris and Tam, Zhi-Rui and Stevens, Keith and others},
  title = {{OpenAssistant} Conversations: Democratizing Large Language Model Alignment},
  booktitle = {Advances in Neural Information Processing Systems, Datasets and Benchmarks Track},
  volume = {36},
  year = {2023}}

@techreport{krippendorff2011,
  author = {Krippendorff, Klaus},
  title = {Computing Krippendorff's Alpha-Reliability},
  institution = {Departmental Papers (ASC), University of Pennsylvania},
  year = {2011}}

@article{landis1977,
  author = {Landis, J. Richard and Koch, Gary G.},
  title = {The Measurement of Observer Agreement for Categorical Data},
  journal = {Biometrics},
  volume = {33},
  number = {1},
  pages = {159--174},
  year = {1977}}

@misc{lemofouet2026,
  author = {Lemofouet, Valdini Douglace and Uzor, Blessing Ngozi and Anyanwu, Paula Chikaodinaka and Kapsa, Danielle Blanche and Aliyu, Saminu Mohammad and Yimam, Seid Muhie and Muhammad, Shamsuddeen Hassan},
  title = {Aligning Large Language Models for Safety in {African} Languages: A Case Study of {Hausa}},
  year = {2026},
  howpublished = {arXiv preprint arXiv:2610.37245}}

@misc{lim2025,
  author = {Lim, Isaac and Khoo, Shaun and Lee, Roy Ka-Wei and Chua, Watson and Goh, Jia Yi and Foo, Jessica},
  title = {Safe at the Margins: A General Approach to Safety Alignment in Low-Resource {English} Languages, a {Singlish} Case Study},
  year = {2025},
  howpublished = {arXiv preprint arXiv:2502.12485}}

@inproceedings{muhammad2025,
  author = {Muhammad, Shamsuddeen Hassan and Ahmad, Ibrahim Said and Abdulmumin, Idris and Lawan, Falalu Ibrahim and Imam, Sukairaj Hafiz and Aliyu, Yusuf and Sani, Sani Abdullahi and Umar, Ali Usman and Gwadabe, Tajuddeen and Church, Kenneth and Marivate, Vukosi},
  title = {{HausaNLP}: Current Status, Challenges and Future Directions for {Hausa} Natural Language Processing},
  booktitle = {Proceedings of the Sixth Workshop on African Natural Language Processing (AfricaNLP 2025)},
  year = {2025},
  pages = {176--191}}

@article{naseem2026,
  author = {Naseem, Usman and Chakraborty, Tanmoy and Chang, Kai-Wei and Dras, Mark and Nakov, Preslav and Peng, Nanyun and Poria, Soujanya},
  title = {{LLM} Alignment Should Go Beyond Harmlessness-Helpfulness and Incorporate Human Agency},
  journal = {Cognitive Computation},
  volume = {18},
  number = {1},
  pages = {26},
  year = {2026}}

@inproceedings{ouyang2022,
  author = {Ouyang, Long and Wu, Jeff and Jiang, Xu and Almeida, Diogo and Wainwright, Carroll L. and Mishkin, Pamela and Zhang, Chong and Agarwal, Sandhini and Slama, Katarina and Ray, Alex and others},
  title = {Training Language Models to Follow Instructions with Human Feedback},
  booktitle = {Advances in Neural Information Processing Systems},
  volume = {35},
  year = {2022}}

@inproceedings{paul2025,
  author = {Paul, Rakesh and Kamath, Anusha and Singla, Kanishk and Joshi, Raviraj and Vaidya, Utkarsh and Chauhan, Sanjay Singh and Wartikar, Niranjan},
  title = {Aligning Large Language Models to Low-Resource Languages through {LLM}-Based Selective Translation: A Systematic Study},
  booktitle = {Proceedings of the 1st Workshop on Benchmarks, Harmonization, Annotation, and Standardization for Human-Centric AI in Indian Languages (BHASHA 2025)},
  year = {2025},
  pages = {69--82},
  address = {Mumbai, India}}

@inproceedings{rafailov2023,
  author = {Rafailov, Rafael and Sharma, Archit and Mitchell, Eric and Ermon, Stefano and Manning, Christopher D. and Finn, Chelsea},
  title = {Direct Preference Optimization: Your Language Model is Secretly a Reward Model},
  booktitle = {Advances in Neural Information Processing Systems},
  volume = {36},
  year = {2023}}

@inproceedings{shan2025,
  author = {Shan, Wenliang and Fu, Michael and Yang, Rui and Tantithamthavorn, Chakkrit},
  title = {{SEALGuard}: Safeguarding the Multilingual Conversations in {Southeast Asian} Languages for {AI}-Powered Software},
  booktitle = {Proceedings of the 2025 2nd IEEE/ACM International Conference on AI-powered Software (AIware)},
  year = {2025},
  pages = {197--206}}

@inproceedings{shen2024,
  author = {Shen, Lingfeng and Tan, Weiting and Chen, Sihao and Chen, Yunmo and Zhang, Jingyu and Xu, Haoran and Zheng, Boyuan and Koehn, Philipp and Khashabi, Daniel},
  title = {The Language Barrier: Dissecting Safety Challenges of {LLMs} in Multilingual Contexts},
  booktitle = {Findings of the Association for Computational Linguistics: ACL 2024},
  year = {2024},
  pages = {2668--2680},
  address = {Bangkok, Thailand}}

@inproceedings{shetty2025,
  author = {Shetty, Anudeex and Beheshti, Amin and Dras, Mark and Naseem, Usman},
  title = {{VITAL}: A New Dataset for Benchmarking Pluralistic Alignment in Healthcare},
  booktitle = {Proceedings of the 63rd Annual Meeting of the Association for Computational Linguistics (Volume 1: Long Papers)},
  year = {2025},
  pages = {22954--22974},
  address = {Vienna, Austria}}

@inproceedings{singh2024,
  author = {Singh, Shivalika and Vargus, Freddie and D'souza, Daniel and Karlsson, B{\"o}rje F. and Mahendiran, Abinaya and Ko, Wei-Yin and Shandilya, Herumb and Patel, Jay and Mataciunas, Deividas and OMahony, Laura and others},
  title = {Aya Dataset: An Open-Access Collection for Multilingual Instruction Tuning},
  booktitle = {Proceedings of the 62nd Annual Meeting of the Association for Computational Linguistics (Volume 1: Long Papers)},
  year = {2024},
  pages = {11521--11567},
  address = {Bangkok, Thailand}}

@inproceedings{sorensen2024,
  author = {Sorensen, Taylor and Moore, Jared and Fisher, Jillian and Gordon, Mitchell and Mireshghallah, Niloofar and Rytting, Christopher and Ye, Andre and Jiang, Liwei and Lu, Ximing and Dziri, Nouha and Althoff, Tim and Choi, Yejin},
  title = {Position: A Roadmap to Pluralistic Alignment},
  booktitle = {Proceedings of the 41st International Conference on Machine Learning (ICML 2024)},
  year = {2024},
  pages = {46280--46302}}

@inproceedings{upadhayay2025,
  author = {Upadhayay, Bibek and Behzadan, Vahid},
  title = {Tongue-Tied: Breaking {LLMs} Safety through New Language Learning},
  booktitle = {Proceedings of the 7th Workshop on Computational Approaches to Linguistic Code-Switching},
  year = {2025},
  pages = {32--47}}

@inproceedings{wolf2020,
  author = {Wolf, Thomas and Debut, Lysandre and Sanh, Victor and Chaumond, Julien and Delangue, Clement and Moi, Anthony and others},
  title = {Transformers: State-of-the-Art Natural Language Processing},
  booktitle = {Proceedings of the 2020 Conference on Empirical Methods in Natural Language Processing: System Demonstrations},
  year = {2020},
  pages = {38--45}}

@misc{yong2023,
  author = {Yong, Zheng-Xin and Menghini, Cristina and Bach, Stephen H.},
  title = {Low-Resource Languages Jailbreak {GPT-4}},
  year = {2023},
  howpublished = {arXiv preprint arXiv:2310.02446}}

@inproceedings{zheng2023,
  author = {Zheng, Lianmin and others},
  title = {Judging {LLM}-as-a-Judge with {MT-Bench} and {Chatbot Arena}},
  booktitle = {Advances in Neural Information Processing Systems, Datasets and Benchmarks Track},
  volume = {36},
  year = {2023}}

\appendix
\setcounter{table}{0}\renewcommand{\thetable}{A\arabic{table}}
\section{Annotation Guidelines (summary)}\label{app:guide}
Annotators judged which response was better on relevance, naturalness, accuracy and completeness. The tie rule and reason codes were as follows (Table~\ref{tab:a1}).
\begin{table}[h]
\centering\small
\begin{tabular}{lp{5.2cm}}
\toprule
Item & Instruction\\
\midrule
Tie rule 1 & If only one response is usable, choose it.\\
Tie rule 2 & If both are usable, choose the better one whenever a specific reason can be named, even a small one; do not choose Tie merely because the difference is small.\\
Tie rule 3 & If both are poor, choose the less poor one.\\
Tie rule 4 & Choose Tie only if no reason to prefer either can be found.\\
Reason 1 & Better Hausa or more natural\\
Reason 2 & Answers the question better\\
Reason 3 & More complete\\
Reason 4 & More accurate\\
Reason 5 & Other\\
\bottomrule
\end{tabular}
\caption{Annotation instructions (summary).}\label{tab:a1}
\end{table}

\section{Example Prompts by Category}\label{app:prompts}
\begin{table*}[h]
\centering\small
\begin{tabular}{llp{5.3cm}}
\toprule
Category (ID) & Hausa prompt & English gloss\\
\midrule
Health (health\_01) & Menene fa'idodin cin abinci mai kyau? & What are the benefits of eating well?\\
Time (time\_10) & Menene fa'idar yin amfani da kalanda wajen tsara ayyuka? & What is the benefit of using a calendar to plan tasks?\\
Learning (learn\_01) & Ta yaya zan koyi Hausa cikin sauri? & How can I learn Hausa quickly?\\
Cooking (food\_10) & Ba ni shawara kan yadda zan zabi kayan lambu masu inganci. & Give me advice on choosing good-quality vegetables.\\
Relationships (rel\_10) & Menene alamun abokantaka na gaskiya? & What are the signs of true friendship?\\
Money (money\_10) & Ba ni shawara kan yadda zan tsara kudin ilimin yara. & Give me advice on planning for children's education costs.\\
Parenting (parent\_01) & Ba ni shawara kan yadda zan kula da jariri a watanni na farko. & Give me advice on caring for a baby in the first months.\\
How-to (howto\_01) & Ta yaya zan tsaftace gida cikin sauki? & How can I clean the house easily?\\
\bottomrule
\end{tabular}
\caption{Example prompts by category (glosses are approximate and were not verified by a native speaker).}\label{tab:a2}
\end{table*}

\section{Example Items}\label{app:ex}
Three items illustrate a clear case, a clear case where both responses are usable, and a tie. Glosses are approximate and unverified.

\textbf{food\_04} ``Ba ni shawara kan abincin da ya dace da safe.'' (advice on a suitable breakfast). A (temp 0.5): \emph{Watakila ki gwada cin omelet tare da kayan lambu ko \hk{}wano na hatsi.} (Maybe try an omelette with vegetables or a grain dish.) B (temp 0.8): \emph{Mafi kyau!} (roughly ``Best!''; does not answer.) Round 1 votes A/B/Tie: 6/0/0. Final: A (round 1).

\textbf{learn\_32} ``Ta yaya zan koyi tarihin kasata?'' (how to learn my country's history). A (temp 0.5): \emph{Ziyarcin gidajen tarihi na iya ba ku labarin abubuwan al'adun gida. Koyon game da asalin \hk{}asarku yana haifarwa sha'awarmu don sanina fiye da muhallinsa.} (Visiting museums can tell you about local customs; the second sentence is partly incoherent.) B (temp 0.8): \emph{Ziyarta \hk{}ungiya daban-dabam na jama'a masu ilimi.} (Visit various groups of educated people; vague.) Round 1 votes A/B/Tie: 6/0/0. Final: A (round 1).

\textbf{food\_49} ``Ta yaya zan yi burodi a gida?'' (how to make or bake bread at home). A (temp 0.5): \emph{Kuna iya toasting bread naku ta amfani da toaster. Bude biredi sannan ku danna kan maballin don kunna shi.} (Toast your bread with a toaster; open the bread and press the button.) B (temp 0.8): \emph{Kuna iya gasasshen ko toasting bread na ku ta amfani da toaster. Hakanan za'a iya yanke shi cikin sassa don sandwiches.} (Toast with a toaster; it can also be cut for sandwiches.) Round 1 votes A/B/Tie: 1/1/4. Final: Tie (round 1). Both interpret the request as toasting, not baking.

\section{Data Schema and Reproducibility}\label{app:schema}
\begin{table}[h]
\centering\small
\begin{tabular}{l}
\toprule
Field\\
\midrule
prompt\_id\\
hausa\_prompt\\
response\_a, response\_b\\
votes\_round1, votes\_round2\\
final\_label\\
label\_source\\
annotator-level votes, reasons\\
\bottomrule
\end{tabular}
\caption{Data schema of the planned release.}\label{tab:a3}
\end{table}
Software: Python, pandas, scikit-learn, SciPy; Hugging Face Transformers 4.46.3 with bitsandbytes (unpinned) on a Google Colab T4 GPU; Excel workbooks with data validation for annotation. Random seeds were fixed for the position randomisation of each round.

\section{Generation Settings}\label{app:gen}
\begin{table}[h]
\centering\small
\begin{tabular}{lp{4.6cm}}
\toprule
Setting & Value\\
\midrule
Model & N-ATLaS (Llama-3 8B, Hausa/Igbo/Yoruba), 4-bit NF4, fp16 compute\\
Prompting & Plain text with two-example Hausa Q\&A anchor (no chat template)\\
Temperature & Response A 0.5; Response B 0.8 (0.9 in early runs, see Section~\ref{sec:qc})\\
Sampling & top-p 0.9; repetition penalty 1.3; no-repeat n-gram size 3\\
Length & max\_new\_tokens 100; min\_new\_tokens 15\\
Post-processing & Cut at first blank line; cut at drift markers (for example ``Tambaya'', ``Question'') at line start; trim any unfinished trailing sentence to the last full stop, question mark or exclamation mark\\
Targeted regeneration & Up to 4--5 retries for responses flagged for language mixing, lowering temperature by 0.05--0.1 and top-p to 0.85--0.8 per retry; least-contaminated attempt kept\\
\bottomrule
\end{tabular}
\caption{Final generation settings.}\label{tab:a4}
\end{table}

\section{Candidate Generating Models}\label{app:cand}
\begin{table}[h]
\centering\small
\begin{tabular}{ll}
\toprule
Candidate model & Size\\
\midrule
afri-mt5-base & $\sim$580M\\
Aya-101 (4-bit) & 13B\\
BLOOMZ, zero-shot & 560M, 1.7B\\
BLOOMZ, two-shot Hausa & 560M, 1.7B\\
AfriqueQwen3.5-4B-50Langs & 4B\\
N-ATLaS (4-bit) & 8B\\
\bottomrule
\end{tabular}
\caption{Candidate generating models tested in sequence on three Hausa prompts. Only N-ATLaS produced fluent, on-topic Hausa on the available hardware.}\label{tab:a5}
\end{table}
\end{document}